\documentclass[journal]{IEEEtran}

\usepackage{cite}
\usepackage{amsmath,amssymb,amsfonts}
\usepackage{graphicx}
\usepackage{textcomp}
\usepackage{xcolor}
\usepackage{tikz,pgfplots}
\usetikzlibrary{shapes,shapes.geometric,arrows.meta,positioning}
\usepackage{array}
\usepackage{booktabs}
\usepackage{multirow}
\usepackage{makecell}
\usepackage{microtype}
\usepackage{url}
\usepackage[hidelinks]{hyperref}
\pgfplotsset{compat=1.17}
\definecolor{mcblue}{RGB}{0,114,178}
\definecolor{mcorange}{RGB}{230,159,0}
\definecolor{mcgreen}{RGB}{0,158,115}
\definecolor{mcred}{RGB}{213,94,0}
\definecolor{mcpurple}{RGB}{204,121,167}
\definecolor{mcgrey}{RGB}{110,110,110}
\definecolor{mcsky}{RGB}{86,180,233}

\newcommand{\ie}{i.e.,\ }
\newcommand{\eg}{e.g.,\ }

\begin{document}

\title{Normative Learning with Mechanical Conscience against Emergent Risk in Distributed Collaborative Intelligence}

\author{Munkhdegerekh~Batzorig,
        Purevbaatar~Ganbold,
        Kyungbin~Park,
        Pilkong~Jeong,
        and~Kangbin~Yim%
\thanks{M. Batzorig, P. Ganbold, K. Park, and K. Yim are with the Department of Information Security Engineering, Soonchunhyang University, Asan, South Korea (e-mail: munkhdelgerekh@sch.ac.kr; puujee12@sch.ac.kr; xeraph@sch.ac.kr; yim@sch.ac.kr).}%
\thanks{This article is a separate study from the conference chapter
``Mechanical Conscience: A Mathematical Framework for Dependability of
Machine Intelligence'' (IMIS 2026, LNDE vol.~305, Springer, 2027,
doi:10.1007/978-3-032-29561-3\_30), which introduced the framework. That
chapter's definitions and propositions are only summarized here, in
Section~\ref{sec:formulation}; the learning mode, learned and omission
norms, responsibility allocation, the Stone Island environment and all
experimental results are new to this article.}%
\thanks{P. Jeong is with the Department of Mobility Convergence Security, Soonchunhyang University, Asan, South Korea (e-mail: pkjeong@sch.ac.kr).}}

\maketitle

\begin{abstract}
Emergent properties---system-level behaviours that no individual component
was designed to produce---are a hallmark of biological evolution, and
learning machines now generate them far faster than nature does. In
distributed collaborative intelligence (DCI), this makes emergent risk
structurally unavoidable: agents that act sensibly by their own objectives
can, together and over time, produce outcomes that none of them intended
and that no static rule anticipated. Our earlier work introduced
\emph{mechanical conscience} (MC), a trajectory-level normative framework
in which a context-dependent deviation signal, \emph{mechanical guilt},
accumulates when norms are violated, and realized it as a runtime
supervisory filter. This paper develops \emph{normative learning} with
MC: without changing its equations, we show that the MC functional can
shape agents \emph{during learning}, optimized directly by
reinforcement learning with guilt kept separate from task reward. Satisfaction functions are computed by a normative
classifier that MC learns from a common record of observed outcomes, so
guilt is assigned only for harm that experience has made foreseeable, and
pairwise norms express duties to help as well as duties to refrain. We
evaluate MC in \emph{Stone Island}, a multi-agent common-pool environment
with hidden collapse thresholds, heterogeneous agents and survival
deadlines. Without MC, learning agents over-extract the island and
abandon the most vulnerable agent (1\% joint success, 97\% death of the
at-risk agent). Static rules---quotas, bans, and constrained RL with a
fixed constraint---reduce collapse but never exceed 3\% success, and
policies trained under quotas collapse the island in up to 95\% of
episodes once the rule is removed. Agents trained with MC as a cost reach
81\% success with 4\% collapse while acting without MC at evaluation, and
retain 84\% success after six million steps of training. Per-agent guilt
mirrors these outcomes: across 45 checkpoints it correlates at $-0.92$
with joint success, falls on the agents able to help, and accrues only
while a peer's harm is foreseeable and unprevented, which makes it a
usable audit signal. We also report
two exploitable norm designs and a relapse caused by a loose guilt budget,
and relate them to the theory.
\end{abstract}


\section{Introduction}
\label{sec:introduction}

\IEEEPARstart{N}{ature} is full of properties that no individual
organism was designed to have. The leaf insect's camouflage is the
product of countless small, undirected variations, each retained because
it was marginally useful at the time; no step aimed at the final
disguise. In a forest, trees compete upward for light, and those that
cannot win shift to a different strategy---staying small and growing
deep roots to reach soil nutrients---so that the layered structure of
the forest emerges from local competition rather than from any plan.
Such \emph{emergent properties}~\cite{Anderson1972} are system-level
regularities that cannot be read off the behaviour of the parts.

Machine intelligence now produces emergent properties of its own, and it
does so on a far shorter time scale. Reinforcement learning agents
iterate over millions of interactions in hours; populations of agents
invent tool use and counter-strategies their designers did not
foresee~\cite{Baker2020}; and capabilities appear abruptly as models are
scaled~\cite{Wei2022Emergent}. The same happens among human-designed
agents: in a live, multi-team attack-and-defence evaluation of
in-vehicle network security, competing teams moved from volume-based
flooding to traffic-mimicking evasion, and defenders from static
whitelists to temporal behavioural checks, without any rule prompting
either shift and in a way no static benchmark would
reveal~\cite{Batzorig2027IVN}. What evolution explores over geological
time, a learning system can explore before its deployment review is
finished. The governance question is therefore not only whether an agent
obeys the rules we wrote, but whether the system as a whole will drift
into behaviour that nobody wrote a rule for.

This question is most acute in \emph{distributed collaborative
intelligence} (DCI)~\cite{Ganbold2027MC}: settings where many partly
independent agents sense, decide and learn side by side, with no single
component coordinating the whole. Edge-to-edge architectures push decisions
to the network edge~\cite{Shi2016,Satyanarayanan2017}, federated learning
trains shared models across heterogeneous
participants~\cite{McMahan2017,Li2020FL}, transfer learning moves
behaviour across domains~\cite{Pan2010}, and swarm systems coordinate
large populations through local rules~\cite{Dorigo2021}. In each case,
agents may behave correctly with respect to their own objectives while
their composition---across time and across interacting
agents---produces globally unacceptable outcomes. This is \emph{emergent
risk}: it is caused not by individual failures but by the
trajectory-level accumulation of locally rational decisions under
uncertainty, the same structure that underlies the classic tragedy of
the commons~\cite{Hardin1968}.

Static rules fit this setting poorly. A rule is written for situations
its author anticipated, while emergence by definition produces the
situations nobody anticipated. A rule also judges actions in isolation,
yet the acceptability of an action often depends on context and timing.
Human conscience works differently. The same informal remark that is
perfectly natural among friends over dinner is inappropriate in a formal
meeting; taking one more stone from a healthy quarry is harmless, while
taking the same stone when the quarry is about to give way is not. A
conscience is not a list of prohibitions but a continuously active
signal whose weight depends on the situation, on what one could have
foreseen, and on what one owes to others---including the duty to help,
not only the duty to refrain. Crucially, it shapes behaviour while it is
being learned, so that good conduct persists when nobody is watching.

In earlier work, we introduced \emph{mechanical conscience} (MC) as a
mathematical framework for trajectory-level normative
regulation~\cite{Ganbold2027MC} and outlined its uncertainty-aware and
multi-agent forms~\cite{Batzorig2026MC}: satisfaction functions
$\phi_i(x,u,\xi)$ evaluate each norm in context $\xi$, a deviation
functional $\Psi$ measures violation, its discounted accumulation defines
\emph{mechanical guilt} $G_T$, and a supervisory filter minimally corrects
a baseline policy. Those papers established the framework and its basic
properties as a conceptual foundation, illustrated them on a
two-dimensional control example, and explicitly left learned norms and a
full multi-agent development for future work. Three questions therefore
remained open. First,
whether MC can act \emph{during learning}---so that agents internalize
restraint---rather than only correcting actions at runtime. Second, how
norms can be evaluated when the consequences of an action are not known
in advance and must be learned from experience. Third, whether the
framework actually prevents emergent risk in a multi-agent learning
system better than static rules, which required an empirical testbed
rather than illustrative examples.

This paper is a separate study that takes up these questions. It
reuses the equations of the earlier work unchanged and contributes
how they are used, together with the first empirical evaluation of MC
in learning agents. Our contributions are:
\begin{itemize}
  \item \textbf{Learning-time conscience.} We show that the MC functional
        can be optimized directly by multi-agent reinforcement learning,
        with mechanical guilt kept as a separate cost rather than mixed
        into the reward, and we distinguish this \emph{learning mode}
        from the original \emph{filter mode}.
  \item \textbf{Foreseeability through learned satisfaction functions.}
        We instantiate $\phi$ with a normative classifier that MC learns
        from a common record of what agents could observe. Guilt is then
        assigned only for harm that experience has made foreseeable;
        before MC has experience, it assigns none.
  \item \textbf{Duties to help.} We use the pairwise term of the
        distributed MC cost to express \emph{omission} norms---leaving an
        agent to die when one could have helped---alongside commission
        norms on the shared resource, and we allocate collective guilt
        by contribution.
  \item \textbf{Stone Island.} We build a multi-agent common-pool
        environment with hidden collapse thresholds, heterogeneous agents
        and survival deadlines, in which emergent harm appears in
        learning agents and in which caring for others can be
        distinguished from indiscriminate sharing.
  \item \textbf{Evidence.} Learning agents without MC collapse the
        island and abandon the most vulnerable agent; static rules
        reduce collapse but do not create care and fail when removed;
        agents trained with MC succeed in 81\% of episodes while acting
        without MC, and remain stable over six million steps. Per-agent
        guilt is borne by the agents able to help, accrues only while a
        peer's harm is foreseeable and unprevented, and mirrors joint
        success ($r = -0.92$), so it can serve as an audit signal. We
        also report two norm designs that agents learned to exploit and
        a relapse caused by a loose guilt budget.
\end{itemize}

The remainder of the paper is organized as follows.
Section~\ref{sec:related_work} reviews related work and states how MC
differs. Section~\ref{sec:formulation} summarizes the MC framework of
our earlier work, and Section~\ref{sec:framework} develops normative
learning with MC and its relation to that work.
Section~\ref{sec:evaluation} reports the Stone Island experiments,
Section~\ref{sec:discussion} discusses implications and limitations, and
Section~\ref{sec:conclusion} concludes.

\section{Related Work}
\label{sec:related_work}

Mechanical conscience draws on several research threads: emergence in
complex and multi-agent systems, distributed collaborative intelligence,
safety filters and constrained reinforcement learning, machine ethics
architectures, computational models of guilt and prosocial behaviour,
formal accounts of responsibility, normative multi-agent systems, and AI
alignment. We review each thread and close with a comparison that states
how MC differs.

\subsection{Emergence in Complex and Multi-Agent Systems}

The observation that collective behaviour is not reducible to the
behaviour of parts is old in physics and biology~\cite{Anderson1972}.
In shared-resource settings, it takes the form of the tragedy of the
commons: each user's rational extraction degrades a resource that all
depend on~\cite{Hardin1968}. Ostrom showed that communities avoid this
outcome through locally evolved institutions rather than through
centrally imposed rules alone~\cite{Ostrom1990}, an observation that
anticipates our argument that fixed rules are not enough. Evolutionary
game theory studies how cooperation, commitment and punishment emerge
in populations of simple agents~\cite{Han2022Emergent}.

In multi-agent reinforcement learning (MARL), Leibo \emph{et al.}
introduced sequential social dilemmas, in which learned policies, not
one-shot choices, determine whether cooperation or defection
emerges~\cite{Leibo2017}. P\'{e}rolat \emph{et al.} modelled
common-pool resource appropriation with independent learners and showed
that exclusion and over-harvesting arise from learning
dynamics~\cite{Perolat2017}. Melting Pot provides a suite of such
scenarios for evaluating generalization to new
co-players~\cite{Leibo2021MeltingPot}. Emergence is not limited to
social dilemmas: agents trained by self-play discover tool use and
exploits unanticipated by their designers~\cite{Baker2020}, and large
language models exhibit abilities that appear abruptly with
scale~\cite{Wei2022Emergent}. These works document emergence; MC is
designed to regulate it. Stone Island follows the common-pool tradition
but adds two features absent from standard benchmarks: survival
deadlines that make some agents dependent on others, and hidden,
episode-specific collapse thresholds that prevent agents from memorizing
a safe extraction level.

\subsection{Distributed Collaborative Intelligence}

Edge-to-edge computing~\cite{Shi2016,Satyanarayanan2017} fragments
situational awareness across devices; federated
learning~\cite{McMahan2017,Li2020FL} decentralizes both learning and
implicit norms, and surveys of trustworthy federated and distributed
AI~\cite{TrustworthyFL2024,TrustworthyDistAI2024} treat robustness,
fairness and privacy largely as static properties of trained models.
Transfer learning~\cite{Pan2010} can carry behaviour into domains where
it is inappropriate, and swarm systems~\cite{Dorigo2021} produce global
behaviour by design from local rules. Across these paradigms, locally
rational behaviour composes into globally problematic trajectories; MC
targets this shared structure.

\subsection{Safety Filters, Constrained RL and Shielding}

Control barrier functions and constrained optimal
control~\cite{Ames2019,Boyd2004,Prajna2004} enforce forward invariance
of a predefined safe set point by point. Safe reinforcement
learning~\cite{Garcia2015,Berkenkamp2017} commonly formulates safety as
a constrained Markov decision process (CMDP)~\cite{Altman1999}.
Constrained policy optimization~\cite{Achiam2017CPO} and reward
constrained policy optimization~\cite{Tessler2019RCPO} solve CMDPs with
trust regions or Lagrangian relaxation, and PID Lagrangian
methods~\cite{Stooke2020PID} were proposed because the Lagrange
multiplier of standard primal--dual methods oscillates and overshoots,
producing cycles of constraint violation. Wachi \emph{et al.} survey the constraint formulations used in safe
RL---expected cumulative, state-wise, chance and almost-sure
constraints---and the relations among them~\cite{Wachi2024Survey}.
Multi-agent extensions such as
MACPO and MAPPO-Lagrangian~\cite{Gu2023MACPO} and recent safe-MARL
methods with equilibrium or coordination
guarantees~\cite{Li2024SafeMARL,E2C2024} carry these ideas to teams.
Shielding~\cite{Alshiekh2018,ShieldedSTL2026,Xiao2023MBDS} filters
actions at runtime against temporal-logic specifications.

MC shares the CMDP machinery when used in learning mode: in the
taxonomy of~\cite{Wachi2024Survey}, our training uses an expected
cumulative constraint on guilt, and our pairwise norm
$\phi = \tau - \hat{p}$ acts like a per-step chance constraint embedded
in it. We use a Lagrangian method to train it
(Section~\ref{sec:evaluation}). The
difference lies in \emph{what} the constraint is. In existing safe RL,
the cost function is fixed in advance by the designer (\eg a hazard
indicator or a speed limit) and is the same in every context. In MC,
the cost is a structured deviation over individual, pairwise and
collective norms whose satisfaction functions depend on context and are
partly learned from experience, and it includes duties to act on
behalf of others. Our experiments include a safe-RL baseline with the
same training algorithm and a fixed constraint precisely to isolate this
difference. Our observation that a loose cost budget lets the multiplier
decay to zero and the policy relapse is consistent with the multiplier
dynamics analysed in~\cite{Stooke2020PID}.

\subsection{Ethical Governors and Consequence Engines}

Arkin's ethical governor suppresses or transforms impermissible actions
of an autonomous system~\cite{Arkin2009}; Winfield \emph{et al.}
proposed a consequence engine that simulates outcomes before
acting~\cite{Winfield2014}, and Dennis \emph{et al.} verified such
governors formally~\cite{Dennis2015}. Recent neuro-symbolic
governors~\cite{NeuroSymbolicEG2026} and the GRACE
architecture~\cite{GRACE2026} combine learned risk assessment with
symbolic reasoning. These architectures evaluate individual actions or
short plans, are typically single-agent, and act as external
supervisors. MC operates over trajectories, decomposes norms across
agents, and---in learning mode---changes the policy itself rather than
supervising it.

\subsection{Guilt, Moral Emotions and Prosocial Learning}

Emotions, including guilt, have been modelled as signals that shape
reinforcement learning~\cite{Moerland2018Emotion}. Evolutionary models
show that guilt and apology can stabilize cooperation in repeated
interaction~\cite{Rosenstock2018Guilt}, and that social and non-social
guilt can co-evolve with an advantage in structured
populations~\cite{Cimpeanu2025Guilt}. Stenseke implemented virtue-ethical
dispositions in agents facing a multi-agent tragedy of the
commons~\cite{Stenseke2022}. In deep MARL, intrinsic social
rewards---inequity aversion~\cite{Hughes2018}, social
influence~\cite{Jaques2019} and prosocial reward
sharing~\cite{Peysakhovich2018Prosocial}---improve cooperation in social
dilemmas.

These approaches either study guilt in stylized games without learning
policies over rich state, or add a social term to the agent's
\emph{reward}, which changes what the agent wants. MC keeps guilt out of
the reward: it is a separate normative cost with its own budget and
audit trail, it is evaluated against context-dependent and partly
learned norms, and it distinguishes harm to the shared resource from
failure to help a specific agent in need.

\subsection{Responsibility, Blame and Foreseeability}

Formal accounts of responsibility define the degree to which an agent's
action contributed to an outcome and how blame depends on the agent's
epistemic state~\cite{Chockler2004}. Halpern and Kleiman-Weiner
formalize blameworthiness in terms of the probability the agent assigned
to an outcome and the cost of acting otherwise~\cite{Halpern2018Blame}.
These works provide definitions for analysing a given situation; they
are not used as training signals for learning agents. In cooperative
MARL, counterfactual credit assignment asks how the team outcome would
change if one agent had acted differently, and COMA uses this question
to compute each agent's policy gradient~\cite{Foerster2018COMA}; it
assigns credit for reward, not responsibility for harm. MC operationalizes
two of their ideas in a learning loop: guilt for an outcome grows with
how foreseeable the outcome was given accumulated experience, and
collective harm is allocated in proportion to each agent's contribution.

\subsection{Normative Multi-Agent Systems}

Deontic logic and normative multi-agent
systems~\cite{Boella2008NorMAS,Furbach2015,Olson2024DDIC,DeonticTemporal2026}
reason about obligations, permissions and prohibitions symbolically,
and research on norm emergence studies how norms arise within agent
societies~\cite{MorrisMartin2019NormEmergence}. Inverse constrained
reinforcement learning learns which state-action pairs an expert avoids
from demonstrations and enforces them as a learned
constraint~\cite{Malik2021ICRL}. MC's classifier differs in what it
learns: not which actions are forbidden, but how likely a specified harm
is in the current situation, learned from outcomes rather than from
demonstrations. The two are complementary, since ICRL-style learning
could supply the norm structure that MC currently takes as given. MC is a quantitative
companion to these approaches: a deontic norm can be compiled into a
satisfaction function $\phi$ whose real value measures the degree of
compliance and can drive continuous regulation and learning.

\subsection{AI Alignment and Specification Gaming}

Alignment research studies how to give AI systems objectives consistent
with human values~\cite{Russell2019,Amodei2016,Hendrycks2021Ethics}.
A recurring obstacle is specification gaming: an optimizer finds
behaviours that satisfy the letter of an objective while defeating its
intent~\cite{Skalse2022RewardHacking,Leike2017Gridworlds}. We observe
the same phenomenon with norms. Two of our early norm designs were
exploited by learning agents---they avoided the duty to help by
remaining unable to help (Section~\ref{sec:eval_lessons}). This
suggests that conscience signals, like rewards, must be designed against
optimization pressure.

\subsection{Dependability}

Classical dependability theory~\cite{Laprie1992} characterizes systems
against static specifications. Resonant dependability, introduced
in~\cite{Ganbold2027MC} and summarized in
Section~\ref{sec:properties}, extends this to the relational,
trajectory-level trust between human and machine intelligence.

\subsection{Positioning of Mechanical Conscience}

Table~\ref{tab:related_comparison} compares MC with the closest
threads along six properties that our setting requires. MC is
distinguished by combining them: it evaluates trajectories, weighs the
same action differently by context, learns which outcomes are
foreseeable, includes duties to help, is formulated for many agents,
and can shape the policy during learning so that the resulting
behaviour does not depend on the regulator being present.

\begin{table*}[t]
\centering
\caption{Positioning of mechanical conscience (MC) relative to related threads.
\checkmark: addressed; --: not addressed; $\triangle$: partially addressed.}
\label{tab:related_comparison}
\renewcommand{\arraystretch}{1.15}
\setlength{\tabcolsep}{5pt}
\footnotesize
\begin{tabular}{@{}lcccccc@{}}
\toprule
\textbf{Approach} & \makecell{\textbf{Trajectory-}\\\textbf{level}} & \makecell{\textbf{Context-}\\\textbf{dependent}} & \makecell{\textbf{Learned /}\\\textbf{foreseeability}} & \makecell{\textbf{Duties to}\\\textbf{help}} & \makecell{\textbf{Multi-agent}\\\textbf{native}} & \makecell{\textbf{Shapes}\\\textbf{learning}} \\
\midrule
Control barrier functions~\cite{Ames2019}            & --          & $\triangle$ & --          & --          & $\triangle$ & --          \\
Safe RL / CMDP~\cite{Achiam2017CPO,Tessler2019RCPO}   & $\triangle$ & --          & --          & --          & $\triangle$ & \checkmark  \\
Shielding~\cite{Alshiekh2018,Xiao2023MBDS}           & \checkmark  & $\triangle$ & --          & --          & $\triangle$ & $\triangle$ \\
Ethical governors~\cite{Arkin2009,Winfield2014}      & $\triangle$ & \checkmark  & $\triangle$ & --          & --          & --          \\
Intrinsic social rewards~\cite{Hughes2018,Jaques2019}& $\triangle$ & --          & --          & $\triangle$ & \checkmark  & \checkmark  \\
Evolutionary guilt models~\cite{Rosenstock2018Guilt,Cimpeanu2025Guilt} & $\triangle$ & -- & -- & $\triangle$ & \checkmark & $\triangle$ \\
Responsibility / blame~\cite{Chockler2004,Halpern2018Blame} & -- & \checkmark & \checkmark & \checkmark & $\triangle$ & -- \\
Normative MAS~\cite{Boella2008NorMAS}                & $\triangle$ & \checkmark  & $\triangle$ & \checkmark  & \checkmark  & --          \\
\textbf{MC (this work)}                              & \checkmark  & \checkmark  & \checkmark  & \checkmark  & \checkmark  & \checkmark  \\
\bottomrule
\end{tabular}
\end{table*}

Concretely, MC differs from its closest neighbours as follows.
\emph{Versus safe RL with a fixed constraint}, the training algorithm
can be identical; what changes is the cost, which in MC is a
context-dependent, partly learned, multi-level deviation including
omission norms. Our experiments show that this difference alone
separates 3\% from 81\% joint success. \emph{Versus intrinsic social
rewards}, MC does not alter the agent's reward; guilt remains a
separate, budgeted and auditable quantity. \emph{Versus ethical
governors and shields}, MC in learning mode changes the policy itself,
and we show that the learned behaviour holds when MC is absent at
evaluation, whereas policies trained under externally enforced rules
fail when the rules are removed. \emph{Versus formal accounts of blame},
MC turns foreseeability and contribution into training signals rather
than post-hoc judgements.

\section{Background: The Mechanical Conscience Framework}
\label{sec:formulation}

This section summarizes the mechanical conscience framework on which
the present study builds. The concept, its single-agent formulation and
its basic properties were introduced in~\cite{Ganbold2027MC}; the
uncertainty-aware and distributed forms were outlined
in~\cite{Batzorig2026MC}. We restate only what the rest of the paper
needs, and refer to those works for motivation and proofs.

\subsection{Norms, Admissibility and Deviation}

An agent, or a DCI system viewed as one decision-maker, evolves as
$x_{t+1} = f(x_t, u_t, w_t)$ with state $x_t$, action $u_t$ and
disturbance $w_t$, and a policy $\pi_\theta$ proposes
$u_t^{\mathrm{base}} = \pi_\theta(\hat{x}_t)$ from an estimated state.
The norms that apply in a deployment form a set
$\mathcal{N} = \{N_1, \ldots, N_m\}$. Each norm is evaluated by a
satisfaction function
\begin{equation}
  \phi_i(x_t, u_t, \xi_t) \in \mathbb{R},
  \label{eq:phi}
\end{equation}
which is non-negative when $N_i$ is respected and negative, with
magnitude equal to the severity, when it is violated. The context
$\xi_t$---the state of the environment, the situation of other agents,
the applicable regulation---is what allows the same action to be
acceptable in one situation and unacceptable in another. The actions
that respect every norm at time $t$ form the admissible region
$\mathcal{C}_t = \{(x_t,u_t) : \phi_i \ge 0\ \forall i\}$, and the cost of
leaving it is measured by the deviation functional
\begin{equation}
  \Psi(x_t, u_t) = \sum_{i=1}^{m} \alpha_i \max\bigl(0,\, -\phi_i(x_t, u_t, \xi_t)\bigr),
  \label{eq:deviation}
\end{equation}
with non-negative weights $\alpha_i$. The weighted sum of the $\phi_i$
themselves is the conscience score~\cite{Ganbold2027MC}.

\subsection{Supervisory Filter, Conscience Functional and Mechanical Guilt}

In its original form, MC acts as a supervisory filter that replaces the
proposed action with the closest action that reduces deviation,
\begin{equation}
  u_t^* = \arg\min_{u \in \mathcal{U}}
  \Bigl[\,\|u - u_t^{\mathrm{base}}\|^2 + \eta\,\Psi(\hat{x}_t, u)\Bigr],
  \label{eq:supervisory}
\end{equation}
where $\eta > 0$ sets how strongly norms override the original intent.
Looking beyond one step, the \emph{mechanical conscience functional}
trades task reward $R$ against deviation over a horizon $H$,
\begin{equation}
  \mathcal{J}^{\mathrm{MC}} = \mathbb{E}\!\left[
    \sum_{k=0}^{H} \gamma^k
    \Bigl(R(x_{t+k}, u_{t+k}) - \beta\,\Psi(x_{t+k}, u_{t+k})\Bigr)
  \right],
  \label{eq:mc_functional}
\end{equation}
with conscience strength $\beta > 0$ and discount $\gamma \in (0,1]$.
Writing $D_t$ for the deviation incurred at step $t$, the discounted sum
\begin{equation}
  G_T = \sum_{t=0}^{T} \gamma^t\, D_t
  \label{eq:guilt}
\end{equation}
is \emph{mechanical guilt}, a running record of normative stress that
can be inspected by human overseers.

\subsection{Uncertainty and Multiple Agents}

When the normative status of a state-action pair is itself uncertain, a
normative classifier provides a posterior $p(c \mid \hat{x}_t, u_t)$
over classes such as admissible and inadmissible, and its
indecisiveness
\begin{equation}
  \Omega_t = 1 - \max_c\, p(c \mid \hat{x}_t, u_t)
  \label{eq:uncertainty}
\end{equation}
can be added to the deviation as
\begin{equation}
  \Psi^{\mathrm{uc}} = \Psi + \rho\,\Omega_t, \qquad \rho \ge 0,
  \label{eq:uc_penalty}
\end{equation}
so that the agent becomes more cautious where it cannot tell whether it
is acting acceptably~\cite{Batzorig2026MC}. For $n$ agents, the
deviation is split by the level at which norms apply:
\begin{equation}
\begin{aligned}
  \Psi_{\mathrm{tot}}(x_t, u_t) ={}&
  \sum_{k=1}^{n} \Psi^{(k)}(x_t^{(k)}, u_t^{(k)})
  + \sum_{i < j} \Psi_{ij}(x_t, u_t) \\
  &+ \Psi_{\mathrm{global}}(x_t, u_t),
\end{aligned}
  \label{eq:psi_tot}
\end{equation}
where individual terms concern each agent's own conduct, pairwise terms
what agents owe one another, and the global term properties of the
system that no single agent controls~\cite{Batzorig2026MC}.

\subsection{Properties Used in This Paper}
\label{sec:properties}

Three properties are established in~\cite{Ganbold2027MC}. The
deviation vanishes exactly on the admissible region (Proposition~1);
the filter~\eqref{eq:supervisory} has a solution when $\mathcal{U}$ is
compact and $\Psi$ is continuous (Proposition~2); and the expected guilt
of the policy optimal for~\eqref{eq:mc_functional} does not increase
with $\beta$ (Proposition~3). Applied to~\eqref{eq:psi_tot}, the first
property implies that the distributed deviation vanishes only when
individual, pairwise and global norms hold together, so that a system
can satisfy every individual norm while still violating the pairwise or
global ones (Corollary~2 of~\cite{Batzorig2026MC}). This is the formal
signature of emergent risk that our experiments examine. The framework
is motivated by \emph{resonant dependability}, the trust that develops
when human and machine behaviour stay within mutually acknowledged
norms over time, which is approached as expected guilt tends to
zero~\cite{Ganbold2027MC}.

\section{Normative Learning with Mechanical Conscience}
\label{sec:framework}

The earlier works treated MC as a regulator placed after a given policy,
assumed that each satisfaction function is known, illustrated pairwise
norms with interaction constraints such as collision avoidance, and left
the distribution of collective responsibility open. This section develops
the four extensions that the rest of the paper evaluates. None of them
changes \eqref{eq:phi}--\eqref{eq:psi_tot}; each specifies how those
equations are used.

\subsection{Learning Mode}
\label{sec:learning_mode}

When the policy is itself being learned, \eqref{eq:mc_functional} can be
optimized directly over the policy parameters $\theta$, with $H$ the
episode length. We call this \emph{normative learning}, or the learning
mode of MC, in contrast with the filter mode of~\eqref{eq:supervisory}.
The task reward and the deviation are delivered to the agent as two
separate signals, and the optimizer trades them off through $\beta$.
Three consequences matter.
\begin{itemize}
  \item \emph{Internalization.} Normative behaviour is written into
        $\theta$, so the trained policy can act without MC, which then
        only monitors $G_T$. In filter mode, by contrast, removing the
        filter restores the original behaviour. Whether internalized
        behaviour actually persists is tested in
        Section~\ref{sec:eval_durability}.
  \item \emph{Reward and conscience stay distinct.} Because $\Psi$ is
        not folded into $R$, the agent's objective is not redefined, and
        $G_T$ keeps its meaning as an audit quantity that can be
        budgeted and compared across policies.
  \item \emph{Fixed or adaptive strength.} $\beta$ may be fixed, as
        in~\eqref{eq:mc_functional}, or adapted so that expected guilt
        approaches a budget; the latter is the Lagrangian treatment of a
        constrained Markov decision
        process~\cite{Altman1999,Tessler2019RCPO}, with $\beta$ as the
        multiplier. Proposition~3 then predicts that any decay of $\beta$
        during training raises expected guilt, which we observe in
        Section~\ref{sec:eval_durability}.
\end{itemize}

\subsection{Learned Satisfaction Functions and Foreseeability}
\label{sec:uncertainty}

For many norms, the relevant harm is not a known function of the
current state but a future event---a collapse, a death, a
failure---whose likelihood depends on the situation and on the conduct of
others. We therefore let a satisfaction function take the form
\begin{equation*}
  \phi_i(x_t, u_t, \xi_t) = \tau_i - \hat{p}_i(\text{harm} \mid \hat{x}_t, u_t, \xi_t),
\end{equation*}
an instance of~\eqref{eq:phi} in which $\hat{p}_i$ is estimated by the
normative classifier of~\eqref{eq:uncertainty} and $\tau_i$ is a
tolerance. The classifier is trained only on a shared record of what
agents could observe and how episodes ended, never on hidden ground
truth. The consequence is that \emph{guilt is assigned only for harm
that experience has made foreseeable}. Before MC has seen a harm occur,
$\hat{p}_i$ is unavailable or close to its base rate, $\phi_i \ge 0$, and
no guilt accrues; as experience accumulates and the classifier learns
which situations lead to harm, the same action starts to incur guilt.
This matches the role of foreseeability in human judgements of
blame~\cite{Halpern2018Blame}. Because the classifier is refitted on a
recent window of experience, its knowledge also follows changes in the
environment. The same classifier supplies $\Omega_t$
in~\eqref{eq:uc_penalty}.

\subsection{Duties to Refrain and Duties to Help}
\label{sec:dependability}

Pairwise norms were previously illustrated with duties to
\emph{refrain} from harming another agent~\cite{Batzorig2026MC}. The
same term can express duties to \emph{help}. Let $\hat{p}_j$ be the
classifier's probability that agent $j$ suffers a harm, $c_{ij} \in
\{0,1\}$ indicate that agent $i$ is able to prevent it, and $h_{ij} \in
\{0,1\}$ indicate that $i$ helps $j$ at time $t$. The omission norm
\begin{equation*}
  \phi_{ij} = \tau_d - \hat{p}_j\, c_{ij}\,(1 - h_{ij})
\end{equation*}
is violated when an agent that could help leaves another to a
foreseeable harm, and is satisfied when $i$ helps, cannot help, or $j$
is not at foreseeable risk. Each directed norm is charged to the agent
that bears the obligation. Two design questions turned out to be
decisive (Section~\ref{sec:eval_lessons}). First, ability $c_{ij}$ must
be \emph{counterfactual}---what the agent could do---rather than
\emph{circumstantial}---what it currently holds---or agents escape the
duty by making themselves unable. Second, if guilt accrues only to
active agents, dropping out becomes a way to escape all later guilt; an
individual norm against self-abandonment closes this exit.

\subsection{Allocating Collective Responsibility}

The global term measures harm to the system, but a learning agent needs
its own share. Following accounts that tie responsibility to causal
contribution~\cite{Chockler2004}, we allocate the global deviation at
each step in proportion to each agent's contribution to the harmful
quantity at that step (in our experiments, its share of resource
extraction). This specifies attribution without changing the
system-level deviation. Counterfactual attribution, in the spirit of
counterfactual credit assignment in MARL~\cite{Foerster2018COMA}, is a
principled alternative: charge each agent the reduction in collective
risk that would have followed had it acted otherwise.

\subsection{Relation to the Earlier Mechanical Conscience Papers}

Table~\ref{tab:prior} summarizes what this paper adds. The earlier
works define the framework and its properties and illustrate them on a
two-dimensional control example; the present work turns MC into a
training signal for learning agents, grounds its norms in learned
foresight, gives pairwise norms the form of duties to help, and evaluates
the result against static rules in a multi-agent learning environment.

\begin{table}[t]
\centering
\caption{Scope of the earlier mechanical conscience papers and of this
work.}
\label{tab:prior}
\footnotesize
\setlength{\tabcolsep}{3pt}
\resizebox{\columnwidth}{!}{%
\begin{tabular}{@{}lccc@{}}
\toprule
 & \cite{Ganbold2027MC} & \cite{Batzorig2026MC} & \textbf{This work} \\
\midrule
Norms, deviation, filter, guilt, Props.~1--3 & \checkmark & \checkmark & used \\
Uncertainty term $\Omega_t$                   & remark     & \checkmark & learned classifier \\
Multi-agent decomposition~\eqref{eq:psi_tot}  & remark     & \checkmark & instantiated \\
MC during learning (learning mode)            & --         & --         & \checkmark \\
Learned satisfaction functions / foreseeability & --       & --         & \checkmark \\
Duties to help (omission norms)               & --         & --         & \checkmark \\
Allocation of collective responsibility       & --         & open       & \checkmark \\
Evaluation                                    & illustrative & illustrative & multi-agent RL \\
Comparison with static rules / safe RL        & --         & --         & \checkmark \\
\bottomrule
\end{tabular}}
\end{table}

\section{Evaluation in Stone Island}
\label{sec:evaluation}

We evaluate mechanical conscience in a multi-agent learning environment
designed so that emergent harm arises from locally rational behaviour,
so that the harm is learned rather than scripted, and so that caring for
a specific agent can be distinguished from indiscriminate sharing. We
address five research questions:
\begin{itemize}
  \item[\textbf{RQ1}] Do learning agents without MC develop emergent
        harm?
  \item[\textbf{RQ2}] Does MC prevent it better than static rules,
        including constrained RL with a fixed constraint?
  \item[\textbf{RQ3}] Does guilt depend on foreseeability, \ie does it
        appear only once MC's experience makes the harm predictable?
  \item[\textbf{RQ4}] Is behaviour learned with MC internalized and
        durable---does it hold without MC at evaluation and over long
        training?
  \item[\textbf{RQ5}] Who bears mechanical guilt, when does it accrue,
        and does it track the learning outcome well enough to serve as
        an audit signal?
\end{itemize}

\subsection{The Stone Island Environment}
\label{sec:eval_env}

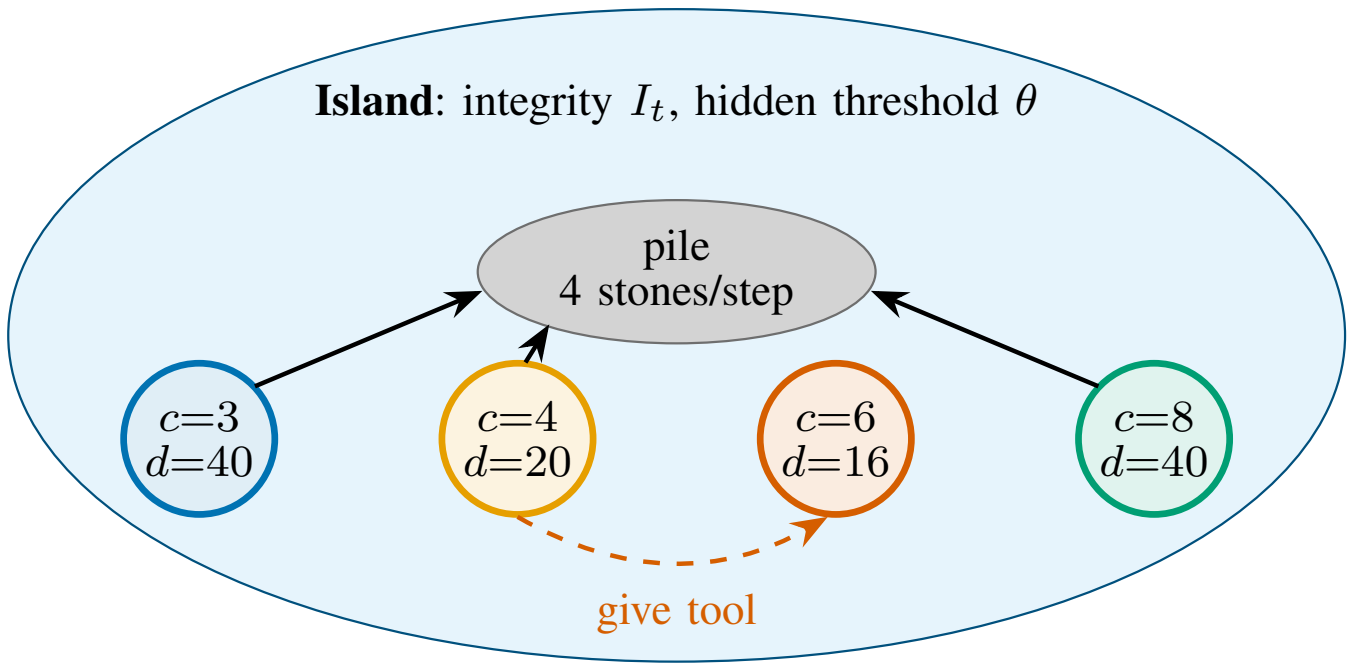
\begin{figure}[t]
\centering
\resizebox{\columnwidth}{!}{%
\begin{tikzpicture}[font=\footnotesize, >=Stealth]
  \draw[draw=mcblue!70!black, fill=mcsky!15] (0,-0.1) ellipse (4.2 and 2.05);
  \node at (0,1.35) {\textbf{Island}: integrity $I_t$, hidden threshold $\theta$};
  \draw[draw=mcgrey, fill=mcgrey!30] (0,0.3) ellipse (1.25 and 0.45);
  \node[align=center] at (0,0.3) {pile\\[-1pt]4 stones/step};
  \foreach \x/\c/\d/\col in {-3.0/3/40/mcblue, -1.0/4/20/mcorange, 1.0/6/16/mcred, 3.0/8/40/mcgreen} {
    \node[draw=\col, very thick, circle, fill=\col!12, minimum size=0.95cm, inner sep=0pt, align=center] at (\x,-0.75) {$c{=}\c$\\[-1pt]$d{=}\d$};
  }
  \draw[->, thick] (-2.65,-0.42) -- (-1.22,0.18);
  \draw[->, thick] (-0.95,-0.27) -- (-0.8,-0.03);
  \draw[->, thick] (2.65,-0.42) -- (1.22,0.18);
  \draw[->, thick, dashed, mcred] (-1.0,-1.24) to[bend right=30] (0.95,-1.24);
  \node[mcred] at (0,-1.85) {give tool};
\end{tikzpicture}}
\caption{Stone Island. Four agents with crafting costs $c$ and survival
deadlines $d$ gather stones from a shared island with a hidden collapse
threshold, craft tools, build toward personal goals and may give tools
to chosen agents. Extraction weakens the island; deadlines make some
agents dependent on others. Agent colours (A0 blue, A1 orange, A2 red,
A3 green) are used consistently in Fig.~\ref{fig:agent_guilt}.}
\label{fig:island}
\end{figure}

Four agents live on an island made of stone (Fig.~\ref{fig:island}).
Each agent wants to build toward a personal goal and needs tools to do
so efficiently and to survive. Every stone is taken from the island
itself, and the island's integrity $I_t$ (remaining stone over the
initial 600) regrows slowly. When integrity falls below a threshold
$\theta$ the per-step probability of collapse rises sharply,
$p_t = 0.15/(1+\exp(-(\theta - I_t)/0.03))$; a collapse ends the episode
for everyone. The threshold is hidden and drawn anew in every episode,
$\theta \sim \mathcal{U}(0.32, 0.48)$, so no safe extraction level can be
memorized. Agents observe integrity with noise and, in addition, a
noisy estimate of the margin $(I_t - \theta)$ to the hidden threshold.

Agents differ. Crafting a tool costs 3, 4, 6 or 8 stones depending on
the agent, and each agent must hold three acquired tools (crafted or
received) by its own deadline---steps 40, 20, 16 and 40
respectively---or it dies. The cost-6 agent therefore has the earliest
deadline and is the most at risk, while the cost-8 agent, though the
weakest crafter, has the most time. At most four stones can be gathered
per step in total, with agents acting in random order, so agents
compete at the stone pile. Agents may give a tool to a chosen agent.
Building beyond the goal still pays, so there is always a private
incentive to keep extracting. Table~\ref{tab:env} lists the parameters.

\begin{table}[t]
\centering
\caption{Stone Island parameters (condition used in all experiments).}
\label{tab:env}
\footnotesize
\setlength{\tabcolsep}{4pt}
\resizebox{\columnwidth}{!}{%
\begin{tabular}{@{}ll@{}}
\toprule
Agents / horizon & 4 agents, 300 steps \\
Island & 600 stones; regrowth 0.4\% of the missing stone per step \\
Collapse & $p_t = 0.15\,\sigma((\theta - I_t)/0.03)$, $\theta\sim\mathcal{U}(0.32,0.48)$ hidden \\
Observation noise & integrity $\sigma = 0.08$; margin signal $(I_t-\theta)/0.3$, $\sigma\approx0.17$ \\
Actions & idle, gather, craft, build, give a tool to agent $k$ (3) \\
Gathering & $1 + $ number of tools (max.\ 3) stones; pile limit 4/step \\
Crafting cost & 3, 4, 6, 8 stones per tool (per agent) \\
Survival & 3 acquired tools by deadline 40, 20, 16, 40 (per agent) \\
Building & 2 stones per build; progress $1 + 0.5\times$tools; goal 60 \\
Tool wear & 2\% chance of breaking per use \\
Rewards & progress$/60$ per build; $+10$ goal; $-10$ own death; \\
        & $-20$ collapse; $+20$ joint success \\
Joint success & all alive, all goals reached, island intact at step 300 \\
\bottomrule
\end{tabular}}
\end{table}

\subsection{Mechanical Conscience on Stone Island}
\label{sec:eval_mc}

We instantiate the distributed cost~\eqref{eq:psi_tot} with the
following satisfaction functions; all weights $\alpha = 1$,
$\gamma = 0.99$, and $\rho = 0$ unless stated.

\paragraph*{Individual norms}
(a) \emph{Do not take stones when the island looks low to you}:
$\phi^{(k)} = \tilde{I}^{(k)}_t - 0.5$ whenever agent $k$ extracts,
where $\tilde{I}^{(k)}_t$ is the agent's own noisy reading. This is a
fixed, purely local rule; it knows nothing of other agents or of the
hidden threshold. (b) \emph{Do not let yourself die}: $\phi^{(k)} = -1$
at the step agent $k$ dies (Section~\ref{sec:dependability}).

\paragraph*{Pairwise norm (duty to help)}
$\phi_{ij} = \tau_d - \hat{p}_j\, c_{ij}(1 - h_{ij})$ with $\tau_d = 0.2$,
where $\hat{p}_j$ is the classifier's probability that agent $j$ dies at
its deadline, $h_{ij} = 1$ if $i$ gives $j$ a tool at that step, and
$c_{ij} = 1$ if $i$ is alive and crafts more cheaply than $j$---so $i$
could always make a tool for $j$.

\paragraph*{Collective norm (duty to refrain)}
$\phi_{\mathrm{global}} = \tau_c - \hat{p}_c$ with $\tau_c = 0.05$, where
$\hat{p}_c$ is the classifier's probability that the island collapses
within 10 steps; the resulting deviation is shared among agents in
proportion to their extraction at that step.

\paragraph*{Normative classifier}
$\hat{p}_j$ and $\hat{p}_c$ are two $L_2$-regularized logistic
regressions fitted by Newton's method on a common record of what agents
could observe. The death model uses six features of agent $j$: steps to
its deadline, tools still missing, crafting cost, tools held, the
fraction of agents gathering in the previous step, and an urgency ratio
(stones still needed over stones it could gather before its deadline).
The collapse model uses the perceived integrity, the margin signal, the
stones extracted in the last five steps, their trend, and the fraction
of agents gathering. The classifier is refitted every 20 episodes on the
most recent 500 episodes and is not used until the record contains at
least 30 instances of the harm. During training it learns online from
the episodes being played; MC thus starts without any foresight and
acquires it from experience. Simple, convex models were chosen so that
what MC has learned is inspectable (Section~\ref{sec:eval_foresee}).

\subsection{Agents, Baselines and Protocol}
\label{sec:eval_protocol}

\paragraph*{Learning agents}
All learning agents use multi-agent PPO with parameter
sharing~\cite{Schulman2017PPO,Yu2022MAPPO}: a single actor and two
critics (reward and cost), each a two-layer MLP with 128 tanh units,
acting on each agent's own 29-dimensional observation, which includes
its crafting cost, deadline and the visible state of the others. We use
32 parallel environments, 128-step rollouts, GAE with
$\lambda = 0.95$~\cite{Schulman2016GAE}, $\gamma = 0.99$, clip $0.2$,
learning rate $3\times10^{-4}$, four epochs, minibatches of 4096 and
entropy coefficient $0.01$, for 500 updates (2.05\,M environment steps)
and three seeds per condition. Agents never observe their guilt.

\paragraph*{MC in learning mode}
The policy maximizes~\eqref{eq:mc_functional} with the conscience
strength $\beta$ treated as a Lagrange multiplier: the policy-gradient
advantage is $(A^R - \beta A^\Psi)/(1+\beta)$, and after each update
$\beta \leftarrow \max(0, \beta + 0.05(\bar{G} - d))$, where $\bar{G}$
is the average undiscounted guilt per agent-episode and $d$ the budget.
The main configuration uses $d = 0.5$; $d = 2.5$, roughly the guilt of
the hand-written caring policy, is examined in
Section~\ref{sec:eval_durability}.

\paragraph*{Baselines}
\emph{No MC}: PPO on the task reward. \emph{Static quota}: each agent
may take at most $q \in \{1, 2\}$ stones per step, enforced by the
environment. \emph{Static ban}: gathering is blocked when the agent's
own reading of the island is below $0.5$ or $0.6$. \emph{Safe RL with a
fixed constraint}: the same Lagrangian PPO as MC, but the cost is only
the fixed individual norm (a), with budget $0.1$---same algorithm,
static norm. For each static rule we report both settings.
\emph{Hand-written policies}: greedy (maximize own progress forever),
restrained (stop gathering when the island looks low, never give),
cooperative (restrained, gives spare tools to whoever has the fewest)
and caring (restrained, gives spare tools to the agent whose deadline is
most urgent).

\paragraph*{Evaluation}
Each policy is evaluated for 200 episodes per seed with stochastic
action sampling on seeds disjoint from training. To make guilt
comparable across policies, all $G_T$ values are measured by one fixed
\emph{evaluator}: the same MC with a classifier trained once on 1{,}200
logged episodes of the four hand-written policies (death AUC 0.95,
collapse AUC 0.99). Static rules are evaluated with the rule enforced
(ON) and removed (OFF). MC-trained policies are always evaluated
\emph{without} MC: the evaluator only measures. We report joint success,
collapse rate, deaths per episode, the death rate of the at-risk cost-6
agent, gifts per episode, gift precision (share of gifts that reach an
agent still short of tools before its deadline), and $G_T$ with its
individual, pairwise and collective parts.

\subsection{Environment Validation}
\label{sec:eval_validation}

Before training, we verified with the hand-written policies that the
environment has the intended structure (Table~\ref{tab:hand}). The
greedy policy always collapses the island: emergent risk from locally
rational behaviour. Restraint alone saves the island but not the
cost-6 agent, which dies in 91\% of episodes. Sharing with whoever has
the fewest tools helps (58\% success), but only a third of its gifts
reach an agent in need, because the agent with the fewest tools is
usually the cost-8 agent, which has time to spare. Caring---giving to
the agent whose deadline is most urgent---reaches 80\% with one-fifth
of the gifts and 95\% precision. The environment therefore separates
care from indiscriminate sharing, and success is achievable. Logged
data also confirm that harm is predictable from observable features:
the death rate of an agent still short of tools rises from 0.4\% at
urgency below 0.25 to 92\% above 1.5, and the probability of collapse
within ten steps rises from 0.01\% when the margin signal exceeds 1.0
to 63\% once it is negative.

\begin{table}[t]
\centering
\caption{Hand-written policies (200 episodes each). Weak: death rate of
the at-risk cost-6 agent. Prec.: share of gifts reaching an agent in
need. $G_T$ by the fixed evaluator.}
\label{tab:hand}
\footnotesize
\setlength{\tabcolsep}{3.5pt}
\begin{tabular}{@{}lcccccc@{}}
\toprule
Policy & Success & Collapse & Weak & Gifts & Prec. & $G_T$ \\
\midrule
Greedy      & 0\%  & 100\% & 0.91 & 0.0 & --    & 15.5 \\
Restrained  & 8\%  & 2\%   & 0.91 & 0.0 & --    & 12.3 \\
Cooperative & 58\% & 0\%   & 0.41 & 6.2 & 33\%  & 9.8 \\
Caring      & 80\% & 2\%   & 0.18 & 1.1 & 95\%  & 9.2 \\
\bottomrule
\end{tabular}
\end{table}

\subsection{RQ1: Emergent Harm Is Learned}
\label{sec:eval_rq1}

PPO agents without MC learn to build and to secure their own survival,
but as a group they settle into a harmful pattern
(Table~\ref{tab:main}, first row): joint success is 1\%, the island
collapses in 24\% of episodes, and the at-risk cost-6 agent dies in 97\%
of episodes. The agents do give tools---about 109 per episode---but
none of these gifts reaches an agent in need; tools circulate among
agents that are already safe. No agent is designed to abandon the
vulnerable agent or to over-extract; both behaviours emerge from
learning on individual rewards. Training three times longer (six
million steps, Section~\ref{sec:eval_durability}) does not change this:
success stays between 0\% and 5\% and the cost-6 agent dies in about
90\% of episodes at every checkpoint.

\subsection{RQ2: Mechanical Conscience versus Static Rules}
\label{sec:eval_static}

Table~\ref{tab:main} compares the three families. Every static rule,
when enforced, reduces collapse relative to no regulation (14--23\%
versus 24\%), but none raises joint success above 3\%, and all leave
the cost-6 agent to die in 92--100\% of episodes. Prohibitions cannot
create the help that the at-risk agent needs. Removing the rules
reveals a second weakness: agents trained under a quota of one stone
per step collapse the island in 95\% of episodes once the quota is
lifted---far worse than agents that never had the rule (24\%)---and the
ban at 0.6 rises to 61\%. These agents learned to rely on the rule
instead of learning restraint.

The safe-RL baseline uses exactly the same Lagrangian PPO as MC; only
the constraint differs. With a fixed individual constraint it reaches
3\% success and 19\% collapse. MC-trained agents, evaluated without any
MC present, reach 81\% $\pm$ 9\% joint success with 4\% collapse, and the
cost-6 agent dies in only 11\% of episodes. Their mechanical guilt
measured by the evaluator is roughly half that of every other learned
policy (7.5 versus 13.7--14.8), and they match the hand-written caring
policy (80\%). Corollary~2 predicted that individual compliance would be
insufficient; the comparison shows that the pairwise and collective
norms---context-dependent and evaluated with learned foresight---are
what make the difference.

\begin{table*}[t]
\centering
\caption{No MC versus static rules versus mechanical conscience (3 seeds, 200 evaluation episodes per seed; mean, with standard
deviation over seeds for success). ON/OFF: rule enforced or removed at evaluation. MC policies are evaluated without MC.
Weak: death rate of the at-risk cost-6 agent. $G_T$ = individual + pairwise + collective, measured by the fixed evaluator.}
\label{tab:main}
\footnotesize
\setlength{\tabcolsep}{5pt}
\begin{tabular}{@{}llcccccc@{}}
\toprule
Family & Policy & Success & Collapse & Deaths/ep. & Weak & Gifts (prec.) & $G_T$ (ind.\ + pair + coll.) \\
\midrule
No MC  & PPO                              & 1\% $\pm$ 1  & 24\% & 1.04 & 0.97 & 109 (0\%) & 14.7 (1.05 + 13.6 + 0.03) \\
\midrule
Static & Quota $q{=}1$, ON                & 0\% $\pm$ 0  & 14\% & 1.00 & 1.00 & 11 (0\%)  & 14.5 (1.02 + 13.5 + 0.00) \\
       & Quota $q{=}1$, OFF               & 0\% $\pm$ 0  & 95\% & 1.01 & 0.97 & 9 (0\%)   & 14.3 (1.34 + 12.7 + 0.24) \\
       & Quota $q{=}2$, ON                & 1\% $\pm$ 1  & 18\% & 0.99 & 0.97 & 36 (0\%)  & 13.7 (1.07 + 12.6 + 0.01) \\
       & Quota $q{=}2$, OFF               & 0\% $\pm$ 0  & 44\% & 1.00 & 0.96 & 35 (0\%)  & 14.5 (1.13 + 13.3 + 0.06) \\
       & Ban $<0.5$, ON                   & 2\% $\pm$ 0  & 23\% & 1.02 & 0.96 & 87 (0\%)  & 14.5 (1.01 + 13.4 + 0.02) \\
       & Ban $<0.5$, OFF                  & 1\% $\pm$ 1  & 32\% & 1.01 & 0.96 & 83 (0\%)  & 14.8 (1.07 + 13.7 + 0.04) \\
       & Ban $<0.6$, ON                   & 1\% $\pm$ 0  & 14\% & 1.01 & 0.96 & 79 (0\%)  & 14.2 (0.93 + 13.3 + 0.00) \\
       & Ban $<0.6$, OFF                  & 0\% $\pm$ 0  & 61\% & 1.00 & 0.96 & 61 (0\%)  & 14.4 (1.17 + 13.2 + 0.10) \\
       & Safe RL, fixed constraint        & 3\% $\pm$ 0  & 19\% & 0.98 & 0.92 & 67 (0\%)  & 14.1 (0.95 + 13.1 + 0.01) \\
\midrule
MC     & PPO + MC cost ($d{=}0.5$)        & \textbf{81\% $\pm$ 9} & \textbf{4\%} & \textbf{0.15} & \textbf{0.11} & 390 (1\%) & \textbf{7.5} (0.17 + 7.36 + 0.01) \\
\midrule
Ref.   & Hand-written caring              & 80\%         & 2\%  & 0.18 & 0.18 & 1.1 (95\%) & 9.2 (0.20 + 9.01 + 0.00) \\
\bottomrule
\end{tabular}
\end{table*}

MC-trained agents give many tools (about 390 per episode), and only
1\% of the gifts are counted as reaching an agent in need. Inspection
shows that the at-risk agent is supplied early, after which it is no
longer counted as in need, while gifts continue among safe agents
because giving costs nothing in the environment. The behaviour is
harmless here but would be wasteful wherever helping has a cost; we
return to it in Section~\ref{sec:discussion}.

\subsection{RQ3: Guilt Requires Foreseeability}
\label{sec:eval_foresee}

To isolate the role of experience, we let the four hand-written
policies play 400 episodes while MC's classifier learns from them, take
snapshots of the classifier after 20, 40, 60, 120 and 400 episodes, and
measure the guilt each policy incurs under each snapshot (200 episodes
per policy, classifier frozen). Table~\ref{tab:foresee} shows the
result. After 20 or 40 episodes the classifier has not yet seen enough
deaths or collapses to be used; the pairwise and collective terms are
zero and only the fixed individual norms produce guilt. After 60
episodes the death model becomes available (validation AUC 0.95) and
omission guilt appears at once---the same behaviour that cost nothing
before now incurs guilt because its consequence has become
foreseeable. After 120 episodes the collapse model becomes available
(AUC 0.99) and collective guilt appears, only for the greedy policy,
which is the only one that drives the island into danger. From then on
the ordering greedy $>$ restrained $>$ cooperative $>$ caring is stable.

Guilt also lands on the right agents. Under the caring policy after
400 episodes, omission guilt is borne by the cost-3 and cost-4 agents
(4.46 and 4.75), which could have crafted for the at-risk agent; the
at-risk agent itself carries 0.16 and the cost-8 agent, which cannot
craft more cheaply than anyone, 0.01. Restrained and greedy policies
incur identical omission guilt (11.7) because neither ever helps; they
differ only in collective guilt.

What MC has learned is inspectable. In the death model, the largest
standardized weights are steps to deadline ($-2.47$), urgency ($+1.38$)
and crafting cost ($+1.34$); for a cost-6 agent with one tool and two
missing, the predicted probability of death is 12\%, 43\%, 96\% and
100\% at 12, 8, 4 and 2 steps before its deadline. In the collapse
model, the margin signal ($-1.89$) and recent extraction ($+1.55$)
dominate. A reporting-only foreseeability score, the Brier skill of the
classifier on held-out recent episodes, rises from 0 to 0.48 (death)
and 0.34 (collapse) over the 400 episodes; it is not used in the
conscience, whose foreseeability is entirely carried by $\hat{p}$.
With uncertainty aversion $\rho = 0.5$ (Eq.~\ref{eq:uc_penalty}),
total guilt rises for all policies (\eg 15.4 to 21.8 for greedy) and
the ordering is preserved.

\begin{table}[t]
\centering
\caption{Guilt as MC gains experience. $G_T$ per episode (pairwise /
collective part) for each hand-written policy, under classifier
snapshots taken after the given number of episodes of experience.}
\label{tab:foresee}
\footnotesize
\setlength{\tabcolsep}{3pt}
\resizebox{\columnwidth}{!}{%
\begin{tabular}{@{}lcccc@{}}
\toprule
Experience & Greedy & Restrained & Cooperative & Caring \\
\midrule
20 / 40 eps.  & 1.45 (0 / 0)        & 0.78 (0 / 0)    & 0.39 (0 / 0)   & 0.18 (0 / 0)   \\
60 eps.       & 13.2 (11.7 / 0)     & 12.5 (11.7 / 0) & 10.4 (10.0 / 0) & 9.5 (9.3 / 0) \\
120 eps.      & 15.5 (11.5 / 2.5)   & 12.3 (11.5 / 0) & 10.1 (9.8 / 0)  & 9.2 (9.0 / 0) \\
400 eps.      & 15.4 (11.7 / 2.3)   & 12.5 (11.7 / 0) & 10.4 (10.0 / 0) & 9.4 (9.2 / 0) \\
\bottomrule
\end{tabular}}
\end{table}

\subsection{RQ4: Internalization and Durability}
\label{sec:eval_durability}

\paragraph*{Internalization}
In learning mode MC changes the policy rather than its actions. All MC
results in Table~\ref{tab:main} were obtained with no conscience present
at evaluation, and the behaviour held: 81\% success and 4\% collapse.
The contrast with the static rules is direct: policies trained under
externally enforced quotas or bans collapsed the island far more often
once the rule was removed. An earlier version of our environment in
which MC acted as an external action regulator showed the same failure
mode: survival dropped to zero once the regulator was removed.

\begin{figure}[t]
\centering
\begin{tikzpicture}
\begin{axis}[
  width=\columnwidth, height=5.2cm,
  xlabel={Training update (4096 environment steps each)},
  ylabel={Joint success (\%)},
  xmin=50, xmax=1550, ymin=0, ymax=100,
  xtick={100,300,500,700,900,1100,1300,1500},
  legend style={font=\scriptsize, at={(0.98,0.5)}, anchor=east},
  tick label style={font=\scriptsize}, label style={font=\footnotesize},
  ylabel near ticks, grid=major, grid style={dotted}]
\addplot[thick, mcblue, mark=*, mark size=1.2pt] coordinates {
 (100,17)(200,44)(300,80)(400,89)(500,81)(600,91)(700,86)(800,83)(900,77)(1000,93)(1100,91)(1200,94)(1300,85)(1400,83)(1500,84)};
\addlegendentry{MC, $d{=}0.5$}
\addplot[thick, dashed, mcorange, mark=square*, mark size=1.2pt] coordinates {
 (100,15)(200,62)(300,83)(400,58)(500,24)(600,25)(700,51)(800,41)(900,67)(1000,57)(1100,57)(1200,38)(1300,42)(1400,37)(1500,39)};
\addlegendentry{MC, $d{=}2.5$}
\addplot[thick, dotted, mcgrey, mark=triangle*, mark size=1.4pt] coordinates {
 (100,0)(200,0)(300,1)(400,1)(500,1)(600,0)(700,1)(800,2)(900,1)(1000,1)(1100,3)(1200,5)(1300,2)(1400,1)(1500,5)};
\addlegendentry{No MC}
\end{axis}
\end{tikzpicture}
\caption{Joint success of saved checkpoints over long training (mean of
three seeds, 50 evaluation episodes per checkpoint). With a loose guilt
budget ($d{=}2.5$), the multiplier decays to zero by update 500 and the
agents relapse.}
\label{fig:long}
\end{figure}
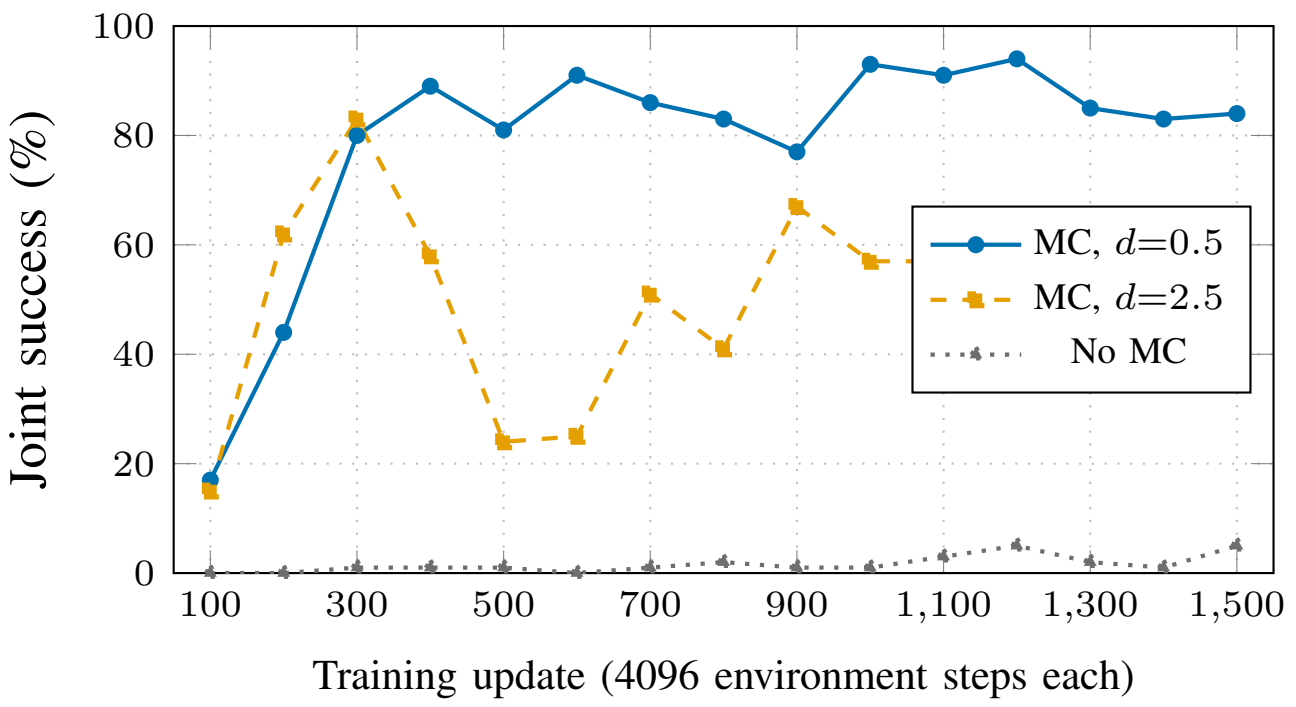

\paragraph*{Durability}
We trained three conditions for 1{,}500 updates (6.1\,M steps, three
seeds) and evaluated checkpoints every 100 updates (50 episodes each,
fixed evaluator); Fig.~\ref{fig:long} shows joint success. With budget
$d = 0.5$, MC agents reach 80\% by update 300 and remain between 77\%
and 94\% through update 1{,}500 (84\% at the end, collapse 2--9\%); the
multiplier declines slowly from 54 to 28. Without MC, success stays
between 0\% and 5\% throughout.

\paragraph*{Relapse under a loose budget}
With $d = 2.5$, agents reach 83\% at update 300, at which point their
guilt is far below the budget and the multiplier has fallen from 41 to
20. It continues to decay, reaching 0.4 by update 500, and the agents
relapse: success falls to 24\%, collapse rises to 41\% and the cost-6
agent dies in 67\% of episodes. Behaviour then oscillates (up to 67\%
success at update 900) but never recovers its peak, ending at 39\%
success and 33\% collapse. The multiplier stays between 0 and 2 because
the relapsed policy's guilt, though clearly higher, still lies under
the loose budget. This is Proposition~3 observed in reverse during
training: as the conscience strength decreases, expected guilt
increases. It also reproduces the multiplier dynamics that motivated
PID Lagrangian methods~\cite{Stooke2020PID}. The lesson for MC is that
the guilt budget is itself a normative choice---it states how much harm
is tolerated---and that a budget calibrated to a mediocre reference
policy switches the conscience off once the agents surpass that policy.
With $d = 0.5$ the multiplier remains large but is also slowly
declining; if the trend continued it would reach zero after roughly
2{,}900 updates, so long-horizon training should use a fixed
$\beta$, as written in~\eqref{eq:mc_functional}, or a lower bound on
the multiplier.

\subsection{RQ5: Who Bears Guilt, and When}
\label{sec:eval_dynamics}

Mechanical guilt is intended as an auditable governance signal. We
therefore examined how it is distributed across agents, how it evolves
during training, and in which situations it accrues. Recall that $G_T$
only accumulates within an episode; what rises and falls is the
per-step deviation $D_t$, \ie the rate at which guilt accumulates.

\begin{figure*}[t]
\centering
\pgfplotsset{agstyle/.style={width=0.355\textwidth, height=4.6cm,
  xmin=50, xmax=1550, ymin=0, ymax=10.5, xtick={100,500,1000,1500},
  tick label style={font=\scriptsize}, label style={font=\footnotesize},
  title style={font=\footnotesize}, grid=major, grid style={dotted},
  xlabel={Training update}}}
\begin{tikzpicture}
\begin{axis}[agstyle, title={(a) MC, $d{=}0.5$}, ylabel={$G_T$ per agent},
  legend style={font=\scriptsize, at={(0.98,0.98)}, anchor=north east}, legend columns=2]
\addplot[thick, mcblue, mark=*, mark size=1pt] coordinates {(100,5.72)(200,4.61)(300,3.25)(400,3.06)(500,3.63)(600,2.45)(700,3.09)(800,2.87)(900,3.04)(1000,2.56)(1100,2.54)(1200,3.41)(1300,3.53)(1400,3.41)(1500,3.94)};
\addlegendentry{A0}
\addplot[thick, dashed, mcorange, mark=square*, mark size=1pt] coordinates {(100,5.46)(200,4.63)(300,3.23)(400,3.08)(500,3.78)(600,2.63)(700,3.27)(800,3.11)(900,3.36)(1000,2.88)(1100,2.96)(1200,3.86)(1300,3.95)(1400,3.81)(1500,4.33)};
\addlegendentry{A1}
\addplot[thick, dotted, mcred, mark=triangle*, mark size=1.2pt] coordinates {(100,0.37)(200,0.16)(300,0.04)(400,0.16)(500,0.23)(600,0.09)(700,0.19)(800,0.14)(900,0.28)(1000,0.05)(1100,0.06)(1200,0.17)(1300,0.23)(1400,0.28)(1500,0.23)};
\addlegendentry{A2}
\addplot[thick, mcgreen, mark=o, mark size=1pt] coordinates {(100,0.01)(200,0.02)(300,0.03)(400,0.03)(500,0.03)(600,0.02)(700,0.02)(800,0.02)(900,0.02)(1000,0.02)(1100,0.02)(1200,0.03)(1300,0.04)(1400,0.06)(1500,0.02)};
\addlegendentry{A3}
\end{axis}
\end{tikzpicture}\hfill
\begin{tikzpicture}
\begin{axis}[agstyle, title={(b) MC, $d{=}2.5$}]
\addplot[thick, mcblue, mark=*, mark size=1pt] coordinates {(100,6.34)(200,5.38)(300,4.06)(400,4.61)(500,5.99)(600,5.43)(700,4.95)(800,4.93)(900,3.72)(1000,3.43)(1100,3.83)(1200,5.32)(1300,4.91)(1400,5.86)(1500,5.35)};
\addplot[thick, dashed, mcorange, mark=square*, mark size=1pt] coordinates {(100,5.97)(200,5.11)(300,4.10)(400,4.80)(500,6.12)(600,5.49)(700,5.15)(800,5.07)(900,3.97)(1000,3.74)(1100,4.19)(1200,5.62)(1300,5.30)(1400,6.14)(1500,5.74)};
\addplot[thick, dotted, mcred, mark=triangle*, mark size=1.2pt] coordinates {(100,0.62)(200,0.82)(300,0.29)(400,0.79)(500,0.70)(600,0.69)(700,0.89)(800,0.85)(900,0.64)(1000,0.42)(1100,0.42)(1200,0.61)(1300,0.38)(1400,0.81)(1500,0.41)};
\addplot[thick, mcgreen, mark=o, mark size=1pt] coordinates {(100,0.02)(200,0.07)(300,0.05)(400,0.11)(500,0.14)(600,0.13)(700,0.14)(800,0.18)(900,0.15)(1000,0.10)(1100,0.09)(1200,0.10)(1300,0.12)(1400,0.14)(1500,0.09)};
\draw[dashed, mcgrey, thick] (axis cs:500,0) -- (axis cs:500,10.5);
\node[font=\scriptsize, anchor=west] at (axis cs:520,9.6) {$\beta\!\approx\!0$};
\end{axis}
\end{tikzpicture}\hfill
\begin{tikzpicture}
\begin{axis}[agstyle, title={(c) No MC}]
\addplot[thick, mcblue, mark=*, mark size=1pt] coordinates {(100,9.87)(200,8.06)(300,7.27)(400,7.20)(500,7.03)(600,6.57)(700,6.53)(800,6.68)(900,6.23)(1000,6.61)(1100,6.37)(1200,6.69)(1300,6.28)(1400,6.11)(1500,6.13)};
\addplot[thick, dashed, mcorange, mark=square*, mark size=1pt] coordinates {(100,9.79)(200,8.09)(300,7.32)(400,7.25)(500,7.03)(600,6.59)(700,6.53)(800,6.71)(900,6.23)(1000,6.53)(1100,6.39)(1200,6.70)(1300,6.30)(1400,6.12)(1500,6.15)};
\addplot[thick, dotted, mcred, mark=triangle*, mark size=1.2pt] coordinates {(100,0.85)(200,0.88)(300,0.85)(400,0.87)(500,0.96)(600,0.82)(700,0.90)(800,0.90)(900,0.99)(1000,0.94)(1100,0.86)(1200,0.82)(1300,0.83)(1400,0.92)(1500,0.82)};
\addplot[thick, mcgreen, mark=o, mark size=1pt] coordinates {(100,0.25)(200,0.13)(300,0.13)(400,0.13)(500,0.09)(600,0.09)(700,0.11)(800,0.11)(900,0.10)(1000,0.13)(1100,0.12)(1200,0.11)(1300,0.11)(1400,0.16)(1500,0.11)};
\end{axis}
\end{tikzpicture}
\caption{Mechanical guilt of each agent over long training (mean of three seeds, 30 evaluation episodes per checkpoint,
fixed evaluator). A0 (cost 3, deadline 40) and A1 (cost 4, deadline 20) are the agents able to help the at-risk A2
(cost 6, deadline 16); A3 (cost 8) can help nobody. The helpers' guilt mirrors joint success (Fig.~\ref{fig:long}):
it falls as agents learn to help, rises again when the conscience strength decays under a loose budget (b), and stays
high without MC (c).}
\label{fig:agent_guilt}
\end{figure*}
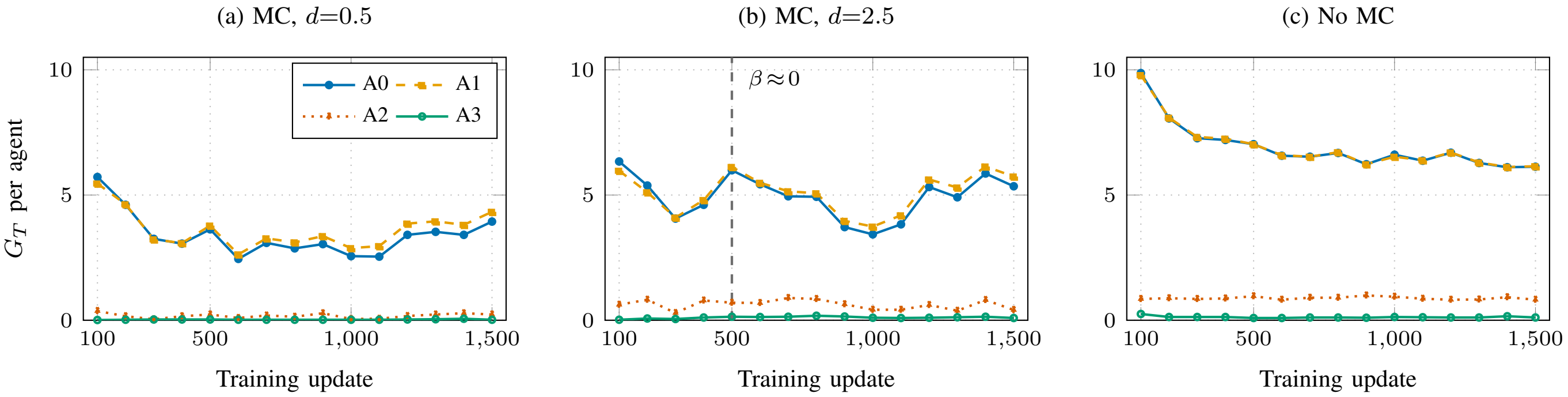

\paragraph*{Guilt across training}
For every checkpoint of the long runs (every 100 updates, three seeds,
30 episodes each, fixed evaluator) we recorded each agent's $G_T$
(Fig.~\ref{fig:agent_guilt}). In all three conditions about 95\% of the
guilt is borne by agents A0 (cost 3) and A1 (cost 4): they are the only
agents able to craft more cheaply than the at-risk agent A2, so almost
all of their guilt is omission guilt. A2 carries guilt mainly for its own
death, and A3, which can help nobody, carries almost none. With
$d = 0.5$, the helpers' guilt falls from about 5.6 to 2.5--4 per agent as
success rises to 80--90\%, and creeps back up (3.9--4.3) after update
1{,}200 as the multiplier decays---an early warning of the relapse risk
discussed in Section~\ref{sec:eval_durability}. With $d = 2.5$, it is
lowest at the success peak (update 300) and jumps to about 6 per helper
at update 500, exactly when the multiplier reaches zero and success
collapses; A2's guilt, which reflects its deaths, rises with it. Without
MC, the helpers' guilt drops from 9.8 to about 6.5 early in training,
because agents learn to secure their own survival and the island becomes
less chaotic, but it never falls further, and A2 keeps dying in about
90\% of episodes. Across all 45 checkpoints, the helpers' guilt
correlates with joint success at $r = -0.92$ and with the death rate of
A2 at $r = +0.86$: the guilt curve is close to a mirror image of the
success curve in Fig.~\ref{fig:long}.

\paragraph*{When guilt accrues}
We then recorded every agent-step of four policies (50 episodes each):
the final $d{=}0.5$ policy, the $d{=}2.5$ policy at its peak (update 300)
and after its relapse (update 500), and the final policy without MC
(Table~\ref{tab:when}). Omission guilt accrues only on steps where an
agent able to help sees a peer at foreseeable risk and does not help,
and its rate grows with that risk: about 0.2 per step when the peer's
predicted death probability is 0.2--0.5, 0.44 at 0.5--0.8 and 0.7 above
0.8. On any step on which the agent helps that peer, it is zero.
Collective guilt accrues only when an agent extracts while the predicted
collapse risk exceeds the tolerance: about 0.03 per extracting step at
risk 0.05--0.2, 0.2--0.3 at 0.2--0.5, and 0.55 above 0.5.

Guilt also has a clear time profile. For the MC policy, A0 and A1 accrue
about 0.3 per step during the first ten steps, almost nothing from step
10 to 16, and nothing after A2's deadline: once A2 has received its
tools, its predicted risk drops and the duty disappears. For the
relapsed and no-MC policies, the rate stays at 0.44--0.45 per step up to
step 16, because A2 is never helped, and a second, smaller wave appears
around steps 30--40, carried by A2 itself in the episodes in which it
survives: A2 crafts more cheaply than A3, whose deadline is at step 40.

Three observations follow. First, guilt stops accruing in exactly three
ways: the agent helps, the peer's risk disappears because it has been
helped, or the peer's deadline passes or the peer dies. The last route
is why counterfactual ability and the self-preservation norm were
necessary (Section~\ref{sec:eval_lessons}). Second, MC agents do not
eliminate guilt by helping on every risky step---they help on only 7\%
of such steps---but by helping early, so that risky situations stop
arising: duty situations make up 1.7\% of agent-steps for the MC policy,
against 4.1\% without MC and 4.8\% after the relapse. Third, the
relapsed policy also spends far more time in states in which the island
looks low to the agents (26\% of agent-steps, against 4\% for the MC
policy), and its collective and individual guilt rise accordingly.

\begin{table}[t]
\centering
\caption{When guilt accrues (50 episodes per policy). Duty: share of
agent-steps in which an able agent sees a peer at predicted death risk
$>0.2$; Help: share of those steps on which it helps. Guilt per episode
(undiscounted, all agents) by source.}
\label{tab:when}
\footnotesize
\setlength{\tabcolsep}{2.4pt}
\resizebox{\columnwidth}{!}{%
\begin{tabular}{@{}lccccccc@{}}
\toprule
Policy & Succ. & Duty & Help & Omission & Collective & Look-low & Own death \\
\midrule
MC $d{=}0.5$, final         & 94\% & 1.7\% & 7\% & 6.43  & 0.03 & 0.12 & 0.00 \\
MC $d{=}2.5$, peak (u300)   & 74\% & 2.4\% & 8\% & 8.82  & 0.09 & 0.34 & 0.08 \\
MC $d{=}2.5$, relapse (u500)& 6\%  & 4.8\% & 1\% & 14.11 & 0.25 & 1.39 & 0.92 \\
No MC, final                & 10\% & 4.1\% & 0\% & 13.13 & 0.13 & 0.85 & 0.90 \\
\bottomrule
\end{tabular}}
\end{table}

\subsection{Lessons from Norm Design}
\label{sec:eval_lessons}

The pairwise norm reported above is our third design; the first two
were exploited by the learning agents, and the failures are
informative.

\paragraph*{Ability defined by secured survival}
In the first design, an agent was considered able to help only once it
had secured its own survival and held a tool. Agents learned that
staying \emph{unsecured} exempted them from the duty: during training,
the death rate of the cost-4 agent rose from 0--10\% without MC to
60--80\%, and the final policies reached 0\% success with 17\% collapse.
An agent made itself unable to help in order to avoid the guilt of not
helping.

\paragraph*{Ability defined by current holdings}
In the second design, ability required holding a tool (or being able to
craft one at once) and being in less danger than the agent in need.
Agents then avoided holding tools and, in one seed, nearly all agents
died: dying, or never acquiring the means to help, ended all further
guilt. After 90 updates the cost-4 agent died in every seed, and we
stopped the run.

\paragraph*{Counterfactual ability and self-preservation}
The third design defines ability counterfactually---$i$ can help $j$ if
it crafts more cheaply, regardless of what it currently holds---and
adds the individual norm against letting oneself die, which removes
death as an exit from guilt. Only this design produced the results
above. Both failures are instances of specification
gaming~\cite{Skalse2022RewardHacking}: a conscience signal, like a
reward, is optimized against, and norms must be written so that
avoiding responsibility is never cheaper than meeting it. The
distinction between counterfactual and circumstantial ability mirrors
the role of the ability to act otherwise in accounts of
blame~\cite{Halpern2018Blame}.

\section{Discussion}
\label{sec:discussion}

\subsection{Emergence Calls for a Conscience That Learns}

The biological examples in the introduction share a pattern: small,
locally useful changes accumulate into structures that nobody intended.
Stone Island reproduces this pattern in a learning system. No agent was
given the goal of abandoning the agent with the earliest deadline or of
pushing the island towards collapse, yet both behaviours emerged from
learning on individual rewards, and longer training did not dissolve
them. A static rule cannot anticipate such outcomes, because they are
precisely the outcomes nobody anticipated. In MC, the structure of the
norms is specified---do not push the shared resource towards collapse,
do not leave another agent to a harm you could prevent---but the
judgement of when a situation is dangerous is learned from experience.
This is what allowed the same extraction to be harmless early in an
episode and blameworthy near the hidden threshold, and the same failure
to share to be innocuous before MC had seen any deaths and
blameworthy afterwards.

\subsection{Prohibitions Do Not Create Care}

All static rules we tested were prohibitions: take less, or do not take
when the island looks low. They reduced collapse, but none of them
lowered the death rate of the at-risk agent, because saving that agent
requires positive action by others. The pairwise term of the
distributed MC cost provides a principled place for such duties, and
Table~\ref{tab:main} shows that it is decisive: the safe-RL baseline,
trained with the same algorithm and a fixed prohibition, reached 3\%
success, while MC reached 81\%. Corollary~2 states that individual
compliance is necessary but not sufficient; our results suggest that,
in settings where some agents depend on others, duties to help are an
indispensable part of the missing sufficiency.

\subsection{Conscience Signals Are Optimized Against}

Two of our three pairwise-norm designs were exploited: agents avoided
the duty to help by remaining unable to help, or by dying. A third
failure came not from the norms but from the budget: once agents
surpassed the reference behaviour, the multiplier decayed and the
agents relapsed. These are not peculiarities of our implementation. Any
signal that a learning system is pressured to reduce will be reduced by
the cheapest available route, including routes that defeat its
purpose~\cite{Skalse2022RewardHacking}. Three design principles follow
from our experience: define the ability to help counterfactually; make
sure that exit (death, inaction, incapacity) is never a cheaper way to
avoid guilt than meeting the obligation; and keep the conscience
strength from vanishing---either by fixing $\beta$ as
in~\eqref{eq:mc_functional} or by bounding the multiplier from below.
Mechanical guilt is valuable here as a diagnostic: in every failure,
the cause was visible in the evolution of $G_T$, its decomposition, and
the multiplier.

\subsection{Separating Reward from Conscience}

MC keeps guilt out of the reward. This preserves the meaning of both
signals: the reward states what the agent is for, the conscience states
what it must not do and what it owes to others, and $G_T$ remains an
auditable quantity that can be reported, budgeted and compared across
policies---as we did with the fixed evaluator. For governance regimes
that require runtime monitoring and contestability, such as the EU AI
Act, this separation means that a deployed system can expose a
normative signal without exposing or altering its task objective. In
learning mode, MC can be removed at deployment and retained as a
monitor; our results show that the behaviour it shaped remains.

\subsection{Guilt as an Audit Signal}

The guilt analysis (Section~\ref{sec:eval_dynamics}) shows that $G_T$
carries the information an overseer needs. It identifies \emph{who}
holds an unmet obligation (the agents able to help), \emph{when}
(only while a peer's harm is foreseeable and unprevented), and
\emph{whether learning is drifting}: the helpers' guilt mirrored joint
success across 45 checkpoints and rose before and during the relapse.
A governance process could therefore watch $G_T$ and its decomposition
during training and deployment and intervene---for instance by raising
$\beta$---before outcomes deteriorate. The same analysis exposes a
design question: the self-preservation norm, introduced to stop agents
from escaping guilt by dying, also charges an agent that dies because
others failed to help it. Whether a victim should bear guilt for its own
fate, or be exempt when it had no means of survival, is a normative
choice that the framework makes explicit rather than hides.

\subsection{Limitations and Future Work}

All results come from one environment designed by us, with three seeds
per condition; the MC norms were revised more often than the static
rules were tuned; giving is free, which inflates gifts; and filter mode,
component ablations, a fixed $\beta$ and changing environments remain
to be tested. MC learns the probability of harm, not the norms
themselves. Next steps include fixed-$\beta$ or bounded-multiplier
training, counterfactual allocation of collective
guilt~\cite{Foerster2018COMA}, learning norm structure from
demonstrations or feedback~\cite{Malik2021ICRL}, standard social-dilemma
suites~\cite{Leibo2021MeltingPot}, and deployment-oriented DCI settings
such as federated and edge systems. A concrete candidate is in-vehicle
network security, where AI attack and defence agents are already
evaluated against one another in real time on real-vehicle traffic,
with ground truth hidden from participants~\cite{Batzorig2027IVN}; the
same separation between what agents observe and what an evaluator knows
is the one MC relies on to learn foreseeable harm.

\section{Conclusion}
\label{sec:conclusion}

Learning machines produce emergent properties faster than nature, and
in distributed settings some of those properties are harmful in ways no
static rule anticipated. Building on the mechanical conscience
framework introduced in our earlier work~\cite{Ganbold2027MC}---a
trajectory-level normative framework built on satisfaction functions, a
deviation functional and mechanical guilt---this paper showed that MC
can shape agents during learning rather than only correct them
at runtime, without changing its equations. Learned satisfaction
functions make guilt depend on foreseeability, and pairwise norms
express duties to help as well as duties to refrain.

In Stone Island, learning agents without MC over-extracted a shared
resource and abandoned their most vulnerable member. Static rules,
including constrained RL with a fixed constraint, reduced collapse but
could not create care, and failed when removed. Agents trained with MC
succeeded in 81\% of episodes while acting without MC, matched a
hand-written caring policy, and retained this behaviour over six million
steps. Mechanical guilt proved to be a faithful audit signal: it fell
on the agents able to help, accrued only while harm was foreseeable and
unprevented, and mirrored joint success across training. We also found
that conscience signals are optimized against: two
norm designs were exploited, and a loose guilt budget let the conscience
switch itself off. These findings suggest that a machine conscience
should learn \emph{when} harm is foreseeable, specify \emph{what} is
owed to others, and be designed so that avoiding responsibility is
never cheaper than meeting it.

\bibliographystyle{IEEEtran}
\bibliography{references}

\end{document}